\documentclass[journal]{IEEEtran}
\usepackage{pgfplots}
\usepackage{subcaption}

\usepackage{amssymb}
\usepackage{algorithm}
\usepackage{algpseudocode}
\usepackage{color}
\usepackage{epsf}
\usepackage{psfrag}
\usepackage{epsfig}
\usepackage{graphicx}
\usepackage{amsfonts}
\usepackage{textcomp}
\usepackage{comment}
\usepackage{footnote}
\usepackage{tablefootnote}
\usepackage[flushleft]{threeparttable}
\usepackage{paralist}
\usepackage{mdwlist}
\usepackage{amssymb}
\usepackage{amsmath}
\usepackage{url}
\usepackage{verbatim}
\usepackage{alltt}
\usepackage{balance}
\usepackage{multirow}
\usepackage{epstopdf}
\usepackage{textcomp}
\usepackage{bbm}
\usepackage{lipsum}
\usepackage{float}
\usepackage{booktabs}
\usepackage{slashbox}
\usepackage[table]{xcolor}
\usepackage{array}
\usepackage{boldline}
\usepackage{caption,setspace}
\usepackage{mathtools}
\usepackage{adjustbox}
\usepackage{upgreek}
\usepackage{ stmaryrd }

\usepackage{calligra}
\usepackage[T1]{fontenc}
\usepackage{ upgreek }
\usepackage{ mathrsfs }
\usepackage{ upgreek }

\usepackage{microtype}
\usepackage{lineno}

\usepackage{amsmath,amsfonts,amssymb}
\usepackage{booktabs}

\usepackage[algo2e,ruled,vlined,linesnumbered]{algorithm2e}

\definecolor{green1}{RGB}{0,175,0}
\definecolor{blue1}{RGB}{0,150,200}

\definecolor{green2}{RGB}{202,255,202}
\definecolor{red2}{RGB}{0,150,200}

\usepackage[colorlinks,urlcolor=black,linkcolor=blue,citecolor=blue]{hyperref}

\usepackage[normalem]{ulem}
\usepackage{cancel}
\usepackage{svg}

\usepackage{cite}
\usepackage{amsmath}
\usepackage{graphicx}

\usepackage{times}
\usepackage{latexsym}

\usepackage[T1]{fontenc}

\usepackage[utf8]{inputenc}

\usepackage{microtype}

\usepackage{inconsolata}

\usepackage{graphicx}
\usepackage{adjustbox}
\usepackage{multirow}
\usepackage{amsmath}
\usepackage{amsfonts}
\usepackage{xcolor}
\usepackage{mathrsfs}

\usepackage{xcolor}
\usepackage{pifont}
\usepackage{subcaption}
\usepackage{colortbl} 

\usepackage{tikz}
\pgfplotsset{compat=1.18}

\usepackage{algorithm}
\usepackage{algpseudocode}

\usepackage{array}
\ifCLASSINFOpdf
\else
\fi
\begin{document}




\title{Generative and Discriminative Vision-Language Approaches to Scientific Figure Panel Classification}

\title{IIT Patna at ``\textit{ICDAR 2026 Competition on Information Extraction from Atomic Layer Deposition/Etching (ALD/E) Scientific Figures}''}

\author{Soumyajyoti Mohanta,
Shresth Kasyap,
Sasmit Shashwat,
Aditya Sharma,
Harsh Raj,
Shobhit Raj,
Neha Reddy Sabbidi,
Ishika Gupta,
Neetish Kumar,
Utsav Kumar Nareti, 
Saba Akram, 
Kumari Priya, 
Bibek Das, 
Chandranath Adak \\
Dept. of CSE, Indian Institute of Technology Patna, India-801106\\
{ \{utsav\_2221cs28, saba\_2422cs15\}@iitp.ac.in}}

\maketitle

\begin{abstract}
Scientific publications in materials science rely extensively on compound figures composed of diverse sub-figure panels to communicate experimental data. Automated classification of these individual panels into a structured, domain-specific taxonomy is a foundational prerequisite for downstream scholarly document understanding tasks, including structured data extraction, knowledge graph population, and scientific visual question answering. This paper presents a unified comparative study of three vision-language methodologies for Task 1 (Classification) of the Sci-ImageMiner Competition at ICDAR 2026, focusing on Atomic Layer Deposition and Etching (ALD/E) literature. We investigate two distinct paradigms: a discriminative framework 
that fuses visual embeddings with figure-caption text embeddings via a learnable gating mechanism;
and two generative conditional text generation frameworks
that adapt the VLMs. Within the generative paradigm, we compare a streamlined, purely visual taxonomy-prompting approach against a diagnostic-driven approach that takes panel-level caption text in the prompt. On the official evaluation test set, the discriminative framework achieves a micro F1 score of 0.72 
the caption-guided generative framework 
achieves a micro F1 score of 0.73, and the taxonomy-prompted generative framework achieves a micro F1 score of 0.77.
\end{abstract}

\begin{IEEEkeywords}
Scientific Figure Classification, Vision-Language Models.
\end{IEEEkeywords}

\section{Introduction}
\label{sec:intro}

Scientific literature relies heavily on graphical representations to convey dense experimental findings. Within materials science and physical engineering, particularly in Atomic Layer Deposition and Etching (ALD/E) research, compound figures routinely combine quantitative plots, such as spectra charts, growth-per-cycle plots, scatter plots, and phase diagrams, with qualitative schematics, such as apparatus and process flow diagrams. Automatically decoding and classifying these individual figure panels into a structured domain taxonomy is a foundational requirement for downstream tasks, including structured knowledge extraction, figure summarization, and scientific visual question answering \cite{survey, FigureNet, flowlearn,looking}.

Recent benchmarks, such as SciFIBench \cite{SciFIBench} and SciVQA \cite{SciVQA}, have demonstrated the substantial challenges involved in interpreting scientific figures and performing multimodal reasoning over their visual and structural content. The Sci-ImageMiner Competition at ICDAR 2026 \cite{icdar2026} extends this research direction to the physical sciences by introducing an annotated dataset of compound ALD/E figures accompanied by a domain-specific taxonomy of scientific panel categories. In Task 1, the objective is to assign the correct figure category to each annotated panel, identified by its bounding box, within a compound scientific figure. Effectively addressing this task requires overcoming three key challenges. First, several taxonomy categories exhibit high visual similarity, making fine-grained discrimination difficult; for example, single-line and multi-line charts, as well as stacked and multi-spectra plots, can share highly similar visual structures. Second, individual panels must be interpreted independently from the broader compound-figure context, requiring the model to capture discriminative visual and semantic cues at the panel level. Third, the dataset exhibits a pronounced long-tail class distribution, with some categories containing five or fewer training examples, thereby making reliable learning and generalization particularly challenging for underrepresented classes.

To address these challenges, we present a comprehensive study of three across both discriminative and generative paradigms. These frameworks 
correspond to three competition submissions from IIT 
Patna, namely {IITP\_CV\_19} (Framework 1), 
{IIT\_PATNA\_CV\_1} (Framework 2), and 
{IITP\_CV\_13} (Framework 3).  Our primary contributions are summarized as follows:

\begin{enumerate}
    \item \textit{Unified characterization of three competing vision-language approaches:} We provide a consolidated  description of three framework. they represent two distinct modeling paradigms: discriminative classification and generative classification using vision-language model.

    \item \textit{Systematic analysis of discriminative and generative paradigms:} We examine one discriminative and two generative approaches under a common evaluation setting. The discriminative system combines high-resolution visual representations with caption embeddings through learnable fusion, while the generative systems formulate panel classification as constrained text generation. This comparison enables an analysis of how architectural formulation influences performance on fine-grained scientific figure classification.
    \item \textit{Empirical analysis:} We investigate the competition results across the three frameworks and analyze the factors underlying the observed performance differences.
\end{enumerate}


\begin{figure*}
    \centering
    \includegraphics[width=0.98\linewidth]{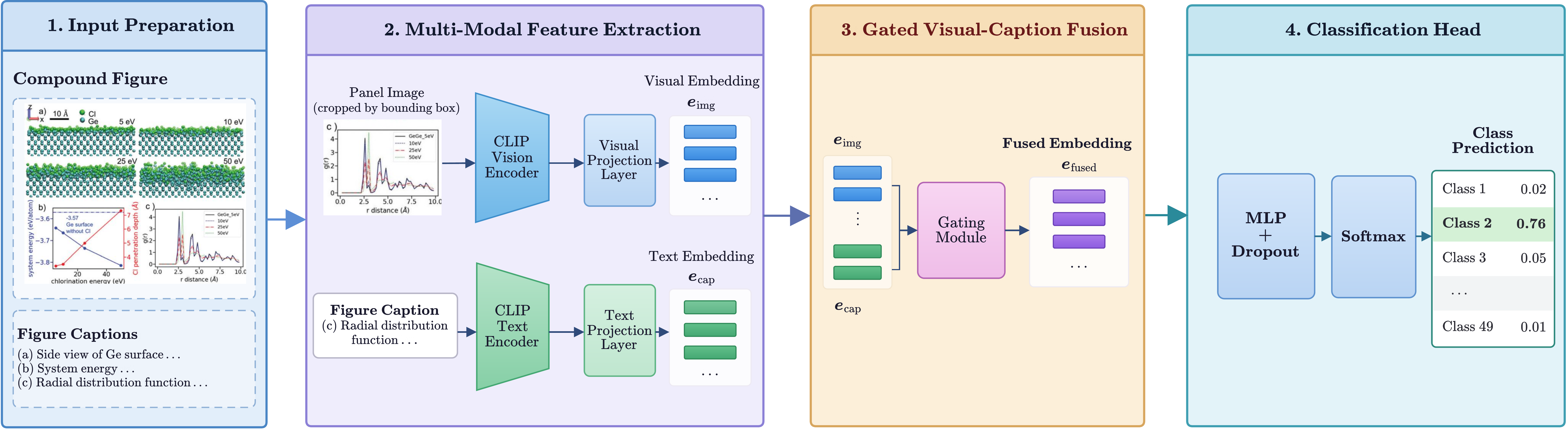}
    \caption{Workflow of Framework 1: Discriminative CLIP-Based Visual–Caption Fusion}
    \label{fig:workflow_1}
\end{figure*}

\section{Task Formulation}

Let $I$ denote a compound scientific figure image accompanied by a set of $N$ panel bounding boxes $\mathcal{B} = \{b_1, b_2, \dots, b_N\}$, where each bounding box $b_i = (x, y, w, h)$ defines the spatial coordinates and dimensions of the $i$-th sub-figure panel. Let $\mathcal{C} = \{c_1, c_2, \dots, c_K\}$ denote the predefined domain-specific taxonomy of $K$ figure types, where $K=49$. The objective is to map each isolated panel image crop $I(b_i)$ to its corresponding ground-truth category $c* \in \mathcal{C}$.

In our discriminative framework, a visual encoder $f_\theta$ maps the cropped panel region $I(b_i)$ to a fixed-dimensional visual embedding $e_v \in \mathbb{R}^d$, while a text encoder $g_\phi$ maps the associated figure caption to a textual embedding $e_t \in \mathbb{R}^d$. A fusion head $h$ combines $e_v$ and $e_t$ into a joint representation $e_{\text{fused}}$, which a linear classification head projects into a probability distribution over the $K$ classes in $\mathcal{C}$. 

In our generative frameworks, we cast panel classification as conditional autoregressive text generation using a VLM $\mathcal{M}_\theta$. We construct a structured text prompt $P$ that explicitly lists all valid class names in $\mathcal{C}$ and instructs the model to identify the panel type. In our summarisation-guided variant, the input also incorporates the per-panel natural-language summarisation $S$. Rather than predicting a discrete logit index, $\mathcal{M}_\theta$ generates a sequence of text tokens $Y = (y_1, y_2, \dots, y_T)$ whose string value corresponds to the natural-language name of the target class $c$. The training objective minimizes the causal language modeling cross-entropy loss exclusively over the target label tokens:   

\begin{equation}
    \mathcal{L}(\theta) = -\sum_{t=1}^{T} \log P(y_t \mid I(b_i), P, [S], y_{<t}; \theta)
\end{equation}

where $y_{<t}$ denotes the previously generated tokens. 

\section{Proposed Methodologies}

\subsection{Panel Extraction and Geometric Pre-processing}

Compound figures in ALD/E literature contain multiple sub-figures arranged in dense layouts. Across all three of our pipelines, individual panels are dynamically cropped from input images using the provided bounding box annotations $(x, y, w, h)$. Here, $(x,y)$ denotes the
coordinates of the upper-left corner, while $w$
and $h$ denote the width and height of the
bounding box, respectively. To ensure pipeline robustness against malformed annotations during both training and inference, we apply a set of geometric validity checks to the annotated regions. Specifically, the bounding-box coordinates are first clamped to the valid image boundaries according to 
\begin{equation}
\begin{split}
    x_1 = \max(0, x), \quad x_2 = \min(W_{\text{img}}, x + w) \\
    y_1 = \max(0, y), \quad y_2 = \min(H_{\text{img}}, y + h)
\end{split}
\end{equation}
where $W_{\text{img}}$ and $H_{\text{img}}$ denote the image width and height, respectively.
This prevents invalid coordinates from producing crops outside the image extent. Bounding boxes with zero or negative area, or missing annotations are treated as unreliable and replaced with the complete compound figure.


\begin{figure*}
    \centering
    \includegraphics[width=0.98\linewidth]{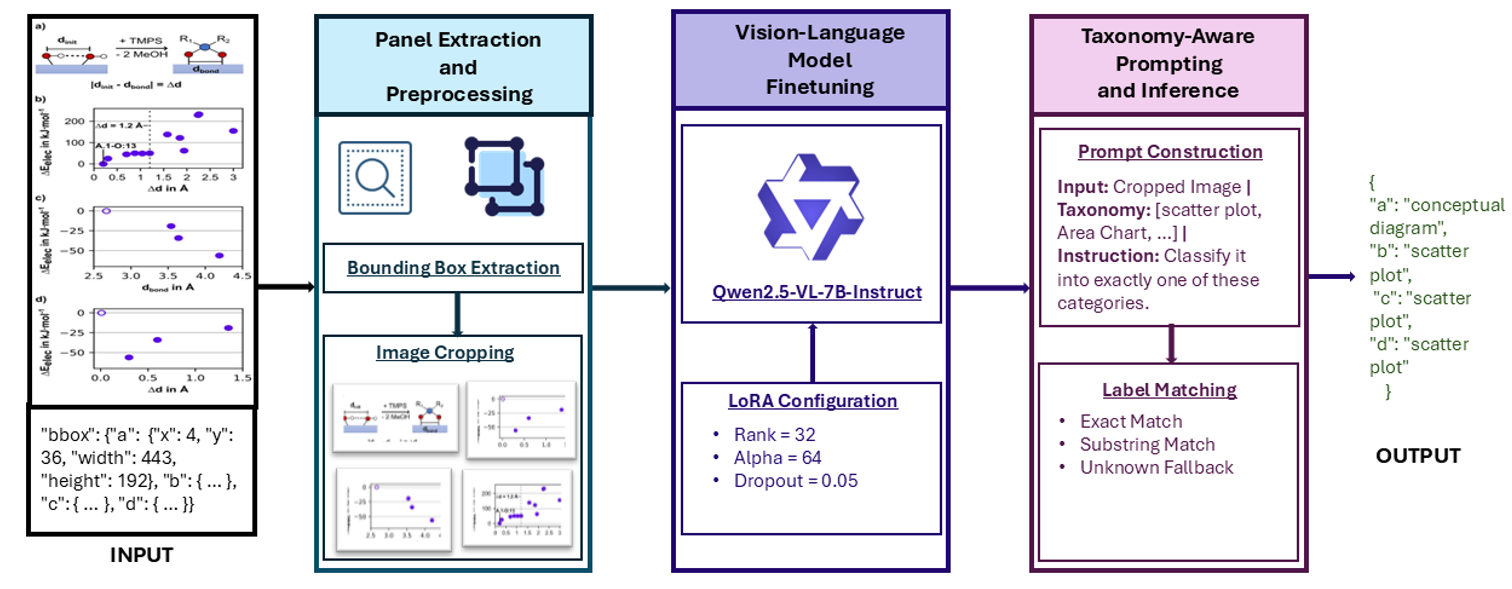}
    \caption{Workflow of the Framework 2: Taxonomy-Aware Generative Method}
    \label{fig:workflow_2}
\end{figure*}

\subsection{Framework 1: Discriminative CLIP-Based Visual-Caption Fusion}

\subsubsection{Visual-Textual Backbone and Fusion Head}

Framework 1, submitted under the team name 
{IITP\_CV\_19}, adopts OpenCLIP ViT-L/14-336 
\cite{clip, clip_scaling} as 
the vision-language backbone for discriminative 
panel classification.
In addition to the visual information, the corresponding figure caption is incorporated as an auxiliary semantic modality. This is motivated by the observation that scientific captions often provide explicit textual descriptions of the underlying visualization, such as ``Scatter plot of deposition rate vs. temperature,'' which can provide useful cues for distinguishing visually similar panel categories. The panel image is encoded using the visual encoder to obtain the visual representation $e_v$, while the associated caption is processed by the text encoder to obtain the textual representation $e_t$. The two modality-specific representations are subsequently projected into $e_{\text{img}}$ and $e_{\text{cap}}$. These representations are then adaptively fused using a learnable sigmoid-activated gating mechanism:

\begin{equation}
    e_{\text{fused}} = (1 - \alpha) \cdot e_{\text{img}} + \alpha \cdot e_{\text{cap}}
\end{equation}

where $\alpha \in [0,1]$ is a learnable gate that determines the relative contribution of the visual and textual representations. The resulting fused representation $e_{\text{fused}}$ is passed to an MLP classification head to predict the corresponding taxonomy category. This design enables the model to dynamically adjust its reliance on visual evidence and caption-derived semantic information according to the characteristics of each panel. Fig. \ref{fig:workflow_1} presents the workflow of Framework 1.

\subsubsection{Augmentation and Loss Function}
To improve robustness to variations in scientific figure appearance and mitigate overfitting, the training pipeline employs a diverse set of image-level augmentations. These include random horizontal flipping with probability $0.5$, shift-scale-rotate transformations with probability $0.4$, and the random application of one of Gaussian blur, sharpening, or median blur with probability $0.3$. In addition, random brightness and contrast adjustment ($p=0.4$), HSV-based color jittering ($p=0.3$), contrast-limited adaptive histogram equalization (CLAHE; $p=0.35$), and CoarseDropout ($p=0.2$) are applied during training. These transformations introduce controlled variations in geometry, appearance, contrast, and local visual information while preserving the semantic identity of the panel.

To address the class imbalance in the dataset, the training objective combines Focal Loss \cite{focal_loss}, with focusing parameter $\gamma=2.0$, and label-smoothed weighted cross-entropy with a smoothing factor $\epsilon=0.08$. The combination is intended to reduce the dominance of frequent classes while encouraging the model to focus on difficult and underrepresented examples

\subsection{Framework 2: Taxonomy-Aware Generative Method}

\subsubsection{LoRA Adaptation on VLM}
Framework 2, submitted under the team name 
{IIT\_PATNA\_CV\_1}, adopts 
Qwen2.5-VL-7B-Instruct \cite{qwen3} 
as the underlying multimodal architecture and 
formulates panel classification as a generative task.
Instead of replacing the pretrained language head with a conventional discriminative classification layer, the model is fine-tuned to directly generate the name of the corresponding taxonomy category. This formulation preserves the pretrained linguistic and multimodal knowledge of the vision-language model, which can be particularly beneficial for interpreting scientific terminology and visually grounded concepts. As illustrated in Fig. \ref{fig:workflow_2}, fine-tuning is performed using Low-Rank Adaptation (LoRA) \cite{lora}. Unlike conventional LoRA configurations that typically adapt only the attention-related projection matrices, this framework introduces trainable low-rank adapters into all projection matrices within each transformer layer. This broader adaptation is motivated by the need to learn domain-specific visual representations and specialized associations between scientific figure structures and their corresponding terminology. The LoRA configuration uses a rank of $r=32$, scaling factor $\alpha=64$, and dropout probability of $0.05$, while keeping the model biases frozen. Consequently, the model can adapt to the competition-specific classification task while substantially reducing the number of trainable parameters compared with full-model fine-tuning.

\subsubsection{Taxonomy-Aware Prompting}
A key challenge in generative classification is ensuring that the model produces valid taxonomy categories rather than arbitrary text or semantically plausible but out-of-domain labels. To address this issue, we employ a taxonomy-aware prompting strategy during both training and inference. The input prompt explicitly lists all valid figure categories defined by the competition taxonomy and instructs the model to generate only the exact name of the corresponding category.
During training, the optimization objective is restricted to the target category tokens by masking all prompt tokens from the loss computation. This ensures that the model learns the mapping from the visual input and task instructions to the target category without unnecessarily optimizing the prompt context. During inference, the model generates a textual response, which is subsequently converted into a valid discrete taxonomy label through a deterministic matching procedure.
First, the generated response is compared against the official taxonomy using a case-insensitive exact-match criterion. If no exact match is obtained, a bidirectional substring-matching strategy is applied to accommodate minor formatting or textual variations in the generated output. If neither criterion produces a valid taxonomy category, the prediction is assigned to an ``unknown'' class. This constrained decoding and post-processing strategy combines the semantic flexibility of generative vision-language models with the strict label-space requirements of the competition evaluation protocol.





\begin{figure*}
    \centering
    \includegraphics[width=0.98\linewidth]{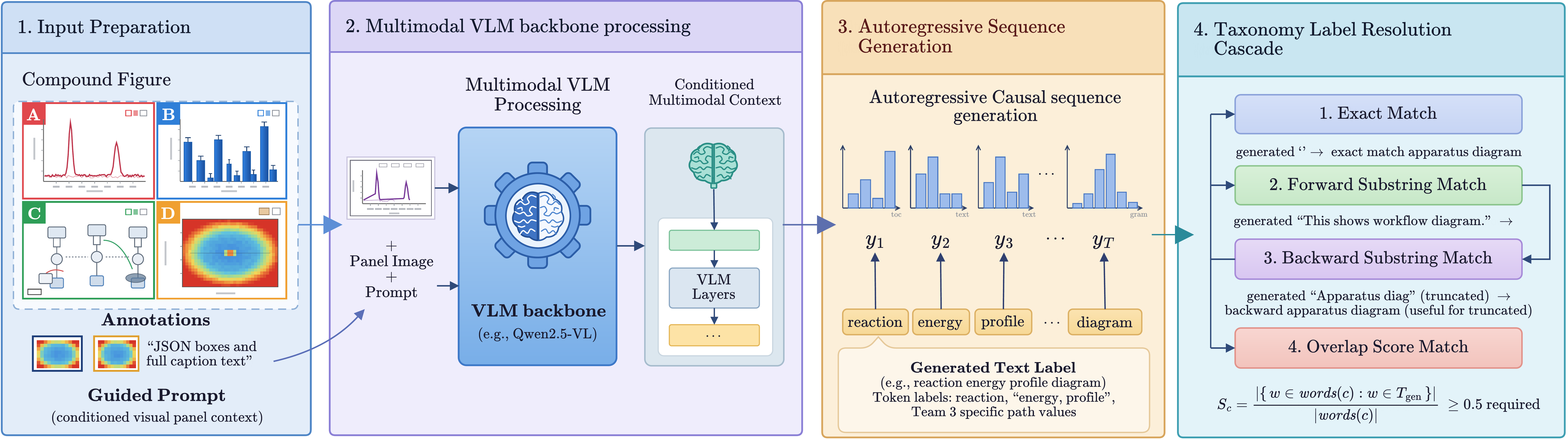}
    \caption{Workflow of the Framework 3: Caption-Guided Generative Method}
    \label{fig:workflow_3}
\end{figure*}

\subsection{Framework 3: Caption-Guided Generative Method}

\subsubsection{High-Rank LoRA Adaptation on VLM}
Framework 3, submitted under the team name 
{IITP\_CV\_13}, also utilizes 
Qwen2.5-VL-7B-Instruct \cite{qwen3} 
as the underlying vision-language backbone. 
This approach increases the capacity of the LoRA adapters to facilitate greater task-specific adaptation. Specifically, trainable low-rank adapters with rank $r=64$ and scaling factor $\alpha=128$ are introduced across all projection modules within each transformer block, with a dropout probability of $0.05$. In addition to the taxonomy information, the structured input prompt incorporates the caption text associated with the target panel. This caption-guided formulation is intended to complement the visual evidence with semantic information that may help distinguish visually similar panel categories.

\subsubsection{Output Normalization}

Since the VLM produces a free-form textual response rather than a categorical probability distribution, an output normalization procedure is applied during inference to map the generated response to one of the predefined taxonomy categories. First, the generated text is lowercased and whitespace-normalized to eliminate superficial formatting differences. The normalized output is then processed through a four-stage deterministic matching cascade. In the first stage, an exact-match criterion is applied, where the generated string is compared directly with the valid taxonomy class names. If no exact match is obtained, the second stage performs forward substring matching, identifying a taxonomy class whose complete name occurs within the generated response. The third stage performs backward substring matching, in which the generated response is checked against the taxonomy names as a substring. This step is particularly useful for recovering truncated generations in which decoding terminates before the complete class name is produced. If all three direct matching strategies fail, for each candidate class $c \in \mathcal{C}$, an overlap score is computed between the words constituting the class name and the words appearing in the panel generated text, $T_\text{gen}$. Specifically, the score is defined as

\begin{equation}
    s_c =
\frac{
\left|\{w \in \text{words}(c) : w \in T_\text{gen}\}\right|
}{
|\text{words}(c)|
}
\end{equation}

The class with the highest overlap score is selected when $s_c \geq 0.5$; otherwise, the generated response is retained as unmatched and flagged for further inspection. This cascade progressively moves from strict lexical matching to increasingly permissive recovery mechanisms, while retaining the predefined taxonomy as the final label space. Fig. \ref{fig:workflow_3} presents the workflow of Framework 3.
\section{Experiments}
\label{sec:exp}
\subsection{Experimental Setup and Evaluation Metrics}

All three frameworks were trained and evaluated on the official Sci-ImageMiner Competition 2026 train, validation, and test splits on system having an NVIDIA A100 80 GB GPU with 192 GB RAM.  Following the official competition protocol, we report accuracy, micro-averaged precision, recall, and F1 score.

\subsection{Comparative Study}

To examine the effects of model architecture, pre-training domain, model scale, and supervised adaptation, we evaluated a sequence of discriminative and generative baselines and summarized results in Table \ref{tab:model-progression}. The initial experiments demonstrate the limitations of relying solely on conventional visual representations for this task. In particular, the fine-tuned ConvNeXt-Tiny \cite{convnext} obtains a micro-F1 score of 0.20 on the validation split, indicating the difficulty of classifying scientific panels using visual features alone. Replacing the visual backbone with BioMedCLIP-PubMed \cite{biomedclip}, which is pre-trained on biomedical image-text data, improves the validation micro-F1 to 0.37. However, the relatively limited performance suggests that representations learned predominantly from biomedical literature do not transfer directly to the specialized visual characteristics and terminology of ALD/E figures. We next investigate whether instruction-tuned vision-language models can provide stronger representations without task-specific fine-tuning. Zero-shot inference using Qwen2.0-2B-Instruct \cite{qwen2} with the taxonomy-aware prompt achieves a validation micro-F1 of 0.44, exceeding the fine-tuned unimodal baselines. Increasing the model capacity and adopting Qwen2.5-VL-7B-Instruct \cite{qwen3} further improves the zero-shot validation micro-F1 to 0.54, with an accuracy of 0.52, demonstrating the benefit of a larger multimodal model for interpreting scientific figure panels. Finally, supervised adaptation produces a substantial improvement over zero-shot inference. The Framework 1 achieves a validation micro-F1 of 0.72. The framework 3 caption-guided training improves micro-F1 of 0.73, while the taxonomy-aware Framework 2 achieves a micro-F1 of 0.77. Overall, the progression from unimodal visual models to domain-specific multimodal representations, larger instruction-tuned VLMs, and finally supervised vision-language adaptation shows a consistent improvement in classification performance, while also highlighting the contribution of task-specific adaptation beyond the capabilities of zero-shot multimodal reasoning.

\begin{table}[!hbt]
\centering
\caption{Performance comparison of various models on validation set}
\label{tab:model-progression}
\begin{adjustbox}{width=0.95\linewidth}
\begin{tabular}{llcccc}
\toprule
\textbf{category} & \textbf{Model} & \textbf{Accuracy} & \textbf{Precision} & \textbf{Recall} & \textbf{F1 Score} \\
\midrule
\multirow{2}{*}{fine-tuned} & ConvNeXt-Tiny \cite{convnext}  & 0.16 & 0.26 & 0.16 & 0.20 \\
& BioMedCLIP-PubMed \cite{biomedclip} & 0.30 & 0.45 & 0.31 & 0.37 \\
\midrule

\multirow{2}{*}{zero-shot} & Qwen2.0-2B-Instruct  & 0.40 & 0.46 & 0.42 & 0.44 \\
& Qwen2.5-VL-7B-Instruct \cite{qwen3}& 0.52 & 0.53 & 0.55 & 0.54 \\
\midrule
\multirow{3}{*}{Proposed} & Framework 1 (IITP\_CV\_19) & 0.72 & 0.73 & 0.72 & 0.72 \\

& Framework 2 (IIT\_PATNA\_CV\_1) & \textbf{0.76} & \textbf{0.79} & \textbf{0.75} & \textbf{0.77} \\

& Framework 3 (IITP\_CV\_13)& {0.72} & {0.75} & {0.72} & {0.73} \\
\bottomrule
\end{tabular}
\end{adjustbox}
\end{table}

\subsection{Leaderboard Results}
Among the three proposed frameworks, Framework 2, submitted under the team name IIT\_PATNA\_CV\_1, achieved the best performance, securing third place in Task 1 (Classification) of the Sci-ImageMiner Competition at ICDAR 2026, with an F1 score of 0.77 on the official test set. The official 
competition leaderboard is presented in 
Appendix~\ref{app:leaderboard} for reference.

\section{Conclusion} 
\label{sec:concl}

In this work, we presented a unified comparative study of three vision-language frameworks developed for Task 1 (Panel Classification) of the 1st Sci-ImageMiner Competition at ICDAR 2026. The study examined both discriminative and generative formulations for fine-grained classification of scientific figure panels within the ALD/E domain. The results demonstrate the potential of generative vision-language models for fine-grained scientific figure classification and highlight the importance of task-specific adaptation, taxonomy-aware prompting, and appropriate training strategies.

Several directions remain open for future research. First, the current post-processing procedures rely on lexical matching between the generated response and the predefined taxonomy; this could be replaced by constrained decoding using a trie-based vocabulary that restricts generation directly to valid taxonomy token sequences. Second, future models could incorporate multi-scale panel representations and region-level attention mechanisms to explicitly focus on discriminative elements such as legends, axis titles, labels, markers, and local plot structures, which may improve separation between visually similar categories. Finally, the proposed generative vision-language framework could be extended beyond panel classification to other Sci-ImageMiner tasks, including structured scientific data extraction, figure summarization, and scientific visual question answering. These extensions would enable a more comprehensive framework for interpreting and reasoning over scientific figures, moving from categorical recognition toward structured and semantically grounded scientific figure understanding.

\section*{Acknowledgment}
The authors acknowledge partial computational support provided by the Aryabhatta Supercomputing Center (ASC), IIT Patna, for this work. 

\bibliographystyle{IEEEtran} 
\bibliography{custom}

\begin{thebibliography}{10}
\providecommand{\url}[1]{#1}
\csname url@samestyle\endcsname
\providecommand{\newblock}{\relax}
\providecommand{\bibinfo}[2]{#2}
\providecommand{\BIBentrySTDinterwordspacing}{\spaceskip=0pt\relax}
\providecommand{\BIBentryALTinterwordstretchfactor}{4}
\providecommand{\BIBentryALTinterwordspacing}{\spaceskip=\fontdimen2\font plus
\BIBentryALTinterwordstretchfactor\fontdimen3\font minus \fontdimen4\font\relax}
\providecommand{\BIBforeignlanguage}[2]{{%
\expandafter\ifx\csname l@#1\endcsname\relax
\typeout{** WARNING: IEEEtran.bst: No hyphenation pattern has been}%
\typeout{** loaded for the language `#1'. Using the pattern for}%
\typeout{** the default language instead.}%
\else
\language=\csname l@#1\endcsname
\fi
#2}}
\providecommand{\BIBdecl}{\relax}
\BIBdecl

\bibitem{survey}
J.~Huang \emph{et~al.}, ``{From detection to application: Recent advances in understanding scientific tables and figures},'' \emph{ACM Computing Surveys}, vol.~56, no.~10, pp. 1--39, 2024.

\bibitem{FigureNet}
R.~Reddy \emph{et~al.}, ``{FigureNet : A Deep Learning model for Question-Answering on Scientific Plots},'' in \emph{IJCNN}, 2019, pp. 1--8.

\bibitem{flowlearn}
H.~Pan \emph{et~al.}, ``{Flowlearn: Evaluating large vision-language models on flowchart understanding},'' in \emph{ECAI/PAIS 2024}, 2024, pp. 73--80.

\bibitem{looking}
C.~A. Clark \emph{et~al.}, ``{Looking beyond text: Extracting figures, tables and captions from computer science papers},'' in \emph{AAAI Workshop: Scholarly Big Data}, vol.~6, 2015.

\bibitem{SciFIBench}
J.~Roberts \emph{et~al.}, ``{SciFIBench: Benchmarking Large Multimodal Models for Scientific Figure Interpretation},'' in \emph{NeurIPS}, vol.~37.\hskip 1em plus 0.5em minus 0.4em\relax Curran Associates, Inc., 2024, pp. 18\,695--18\,728.

\bibitem{SciVQA}
E.~Borisova \emph{et~al.}, ``{SciVQA 2025: Overview of the first scientific visual question answering shared task},'' in \emph{SDP 2025}, 2025, pp. 182--210.

\bibitem{icdar2026}
F.~Ahmed \emph{et~al.}, ``{ICDAR 2026 Competition on Information Extraction from Atomic Layer Deposition/Etching (ALD/E) Scientific Figures},'' in \emph{ICDAR}.\hskip 1em plus 0.5em minus 0.4em\relax Springer, 2026, pp. 319--335.

\bibitem{clip}
A.~Radford \emph{et~al.}, ``{Learning transferable visual models from natural language supervision},'' in \emph{ICML}, 2021, pp. 8748--8763.

\bibitem{clip_scaling}
M.~Cherti \emph{et~al.}, ``{Reproducible scaling laws for contrastive language-image learning},'' in \emph{CVPR}, 2023, pp. 2818--2829.

\bibitem{focal_loss}
T.-Y. Lin \emph{et~al.}, ``{Focal loss for dense object detection},'' in \emph{ICCV}, 2017, pp. 2980--2988.

\bibitem{qwen3}
A.~Yang \emph{et~al.}, ``Qwen2.5 technical report,'' \emph{arXiv:2412.15115}, 2024.

\bibitem{lora}
E.~J. Hu \emph{et~al.}, ``Lo{RA}: Low-rank adaptation of large language models,'' in \emph{ICLR}, 2022.

\bibitem{convnext}
Z.~Liu \emph{et~al.}, ``A convnet for the 2020s,'' in \emph{CVPR}, 2022, pp. 11\,976--11\,986.

\bibitem{biomedclip}
S.~Zhang \emph{et~al.}, ``{BiomedCLIP}: a multimodal biomedical foundation model pretrained from fifteen million scientific image-text pairs,'' \emph{arXiv:2303.00915}, 2023.

\bibitem{qwen2}
P.~Wang \emph{et~al.}, ``Qwen2-vl: Enhancing vision-language model's perception of the world at any resolution,'' \emph{arXiv:2409.12191}, 2024.

\end{thebibliography}

\appendices

\section{Official Competition Leaderboard}
\label{app:leaderboard}

\begin{figure*}[!t]
    \centering
    \includegraphics[width=0.90\textwidth]
    {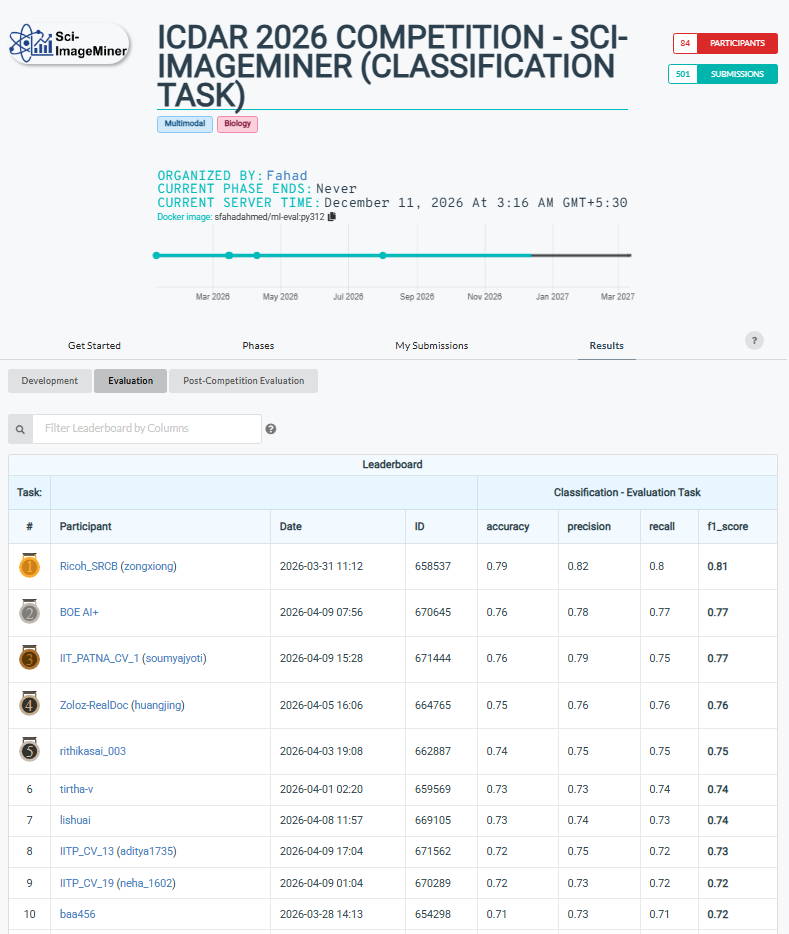}
    \caption{Official leaderboard for Task 1 (Classification) 
    of the Sci-ImageMiner Competition at ICDAR 2026.}
    \label{fig:leaderboard}
\end{figure*}

Fig.~\ref{fig:leaderboard} presents
the official leaderboard for Task 1 (Classification) 
of the Sci-ImageMiner Competition at ICDAR 2026. 
Our taxonomy-aware generative framework (Framework 2), 
submitted under the team name {IIT\_PATNA\_CV\_1}, 
secured third place with an F1 score of 0.77. 
The complete leaderboard is publicly accessible 
through the official competition platform, Codabench, 
at the following link: 
\href{https://www.codabench.org/competitions/12901/\#/results-tab}
{Official Competition Leaderboard}.

\end{document}